\documentclass[10pt,twocolumn,letterpaper]{article}

\usepackage[pagenumbers]{cvpr} 

\usepackage{cuted} 

\usepackage{currfile} 

\usepackage{caption} 

\usepackage[table]{xcolor}
\usepackage[most]{tcolorbox}
\usepackage{multirow}

\definecolor{correct}{RGB}{173, 173, 173}
\definecolor{incorrect}{RGB}{192, 0, 0}
\definecolor{myred}{RGB}{140,21,21}
\definecolor{myorange}{HTML}{BF360C}
\definecolor{cvprblue}{rgb}{0.21,0.49,0.74}

\usepackage[pagebackref=false,colorlinks,citecolor=myred,urlcolor=myred, linkcolor=myred]{hyperref}
\usepackage[capitalize]{cleveref}

\newcommand{\circled}[1]{
    \tikz[baseline=(char.base)]{
    \node[shape=circle, text=myred, draw=myred, fill=myred!5, inner sep=1pt, minimum size=1.2em] (char) {#1};
    }
}

\newcommand{\finding}[2]{
  \begin{tcolorbox}[colback=myred!7, colframe=myred!66, boxrule=1.5pt, arc=2mm, left=3mm, right=3mm, top=2mm, bottom=2mm,
  ]
  \noindent\textbf{Finding #1.}\quad #2
  \end{tcolorbox}
}

\def\confName{CVPR}
\def\confYear{2027}
\def\method{WorldRUA\xspace}

\title{HERON-WorldRUA-Preview: Agentic Robots That Understand Their World\\ Instead of Memorizing Tasks}

\author{
Baorui Ma$^{1\dagger}$ \quad Qihao Sun$^{1}$ \quad Jiahui Yang$^{1}$ \quad Zhiqiang Wang$^{1}$ \quad Zheyuan Jiang$^{1}$ \quad Chen Yu$^{1\dagger}$ \\[0.6em]
\normalsize $^{1}$ScalaBot
\\
{\tt\small chenyu@noetixrobotics.com, mabaorui2014@gmail.com}
}

\begin{document}
\maketitle
\begin{abstract}

Agentic robots place a frozen vision-language model in the control loop, promising generality where a new task requires only a new instruction.
However, leading agents rely on per-task programs, skill pages, and practice memories, memorizing scene-tuned execution details that fail to transfer across tasks or novel objects.
Our analysis of released agents places the bottleneck in execution rather than reasoning, as these per-task priors prove critical not over long horizons but in fine-grained contact and part mating, where most agents fail.
This failure stems from encoding policies as code while leaving the physical environment unmodeled.
Without tracking scene and grasped objects to validate motions before execution, agents detect unexpected contacts or missed grasps only in subsequent observations, precluding recovery.
We therefore propose \textbf{\method}, a two-level agentic robot whose shared capability level models the robot embodiment, scene geometry, and grasped objects as an explicit state in code.
Within each episode, an inner loop writes this state from calibrated RGB views, validates candidate trajectories via zero-step dry runs before execution, and corrects the state online through wrist-camera finger aperture sensing and contact reflexes.
At the task level, specification reduces to the success criterion and at most five optional textual hints free of numerical values.
Without practice, per-task programs, or depth input, \method achieves 71.74\% success without hints and 74.44\% with hints on RoboDojo, surpassing the 68.87\% official leader, and transfers zero-shot to 126 unseen RoboVoLo tasks at 89.7\%.
Code will be released publicly.
\end{abstract}    
\section{Introduction} \label{sec:intro}

Foundation models have established two primary paradigms for robotic manipulation.
Vision-language-action models and world action models learn end-to-end policies from robot demonstrations, encoding manipulation knowledge in network weights~\citep{intelligence2025pi05,guo2026vpp2}.
By contrast, agentic robots place a frozen vision-language model in the control loop~\citep{liang2023codeAsPolicy,zhang2026harnessvla,chen2026voloagent,chen2026amp,gao2026hexashell}.
Given a task instruction and camera images, the model generates code to invoke perception and motion interfaces and revises it from visual feedback.
Because high-level reasoning and planning capabilities stem from pretraining, this approach requires substantially less robot training data than end-to-end policies.
In principle, adapting to a new task requires only a new instruction, making generality the defining promise of this paradigm~\citep{chu2026openrua,chen2026amp}.

However, leading agents do not achieve their performance from instructions alone.
Instead, they rely on per-task priors, including dedicated per-task programs~\citep{si2026pyrualean,liu2026go3nano}, skill pages of tuned parameters and workarounds~\citep{gao2026hexashell}, or episodic memories accumulated through prior practice on the target task~\citep{chen2026amp}.
Such reliance induces task-level overfitting, memorizing individual tasks rather than generalizing across them.
To establish the extent and root cause of this reliance, we systematically audit released agents on the RoboDojo benchmark~\citep{chen2026robodojo}, examining official leaderboard scores, recorded failure rollouts, per-task priors, and ablations.
This audit confirms that per-task priors drive the leading scores and raises three diagnostic questions.
\circled{1} \textit{\textbf{What do per-task priors encode, and do they transfer across tasks or novel objects?}}
\circled{2} \textit{\textbf{Where in execution do agents fail without them?}}
\circled{3} \textit{\textbf{Why can the vision-language model not resolve these failures online?}}

Answering these questions reveals that memorizing tasks is merely a symptom of acting blind to the physical world in front of the robot.
What leading agents store per task predominantly consists of execution particulars tuned on earlier trials, such as grasp heights, gripper widths, and control scripts, which fail to transfer once the task or object geometry changes (\cref{sec:diag_what}).
Agents rely on these particulars not for high-level reasoning over long horizons, which the pretrained model already handles, but for millimeter-scale physical interaction during grasping, placement, and part mating (\cref{sec:diag_where}).
The model cannot resolve such interactions online because its policy code commands motions into an unmodeled workspace (\cref{sec:diag_why}).
Without an explicit physical state, nothing in the loop tests whether a candidate grasp or insertion is geometrically feasible before motion begins, while echoed gripper states and post-motion camera turns expose missed grasps or slips only after the scene is disrupted (\cref{sec:diag_synthesis}).

To replace task memorization with online physical understanding, we propose \textbf{\method}, a two-level agentic robot that maintains an explicit metric state in code (\cref{fig:method}).
Whereas Code as Policies~\citep{liang2023codeAsPolicy} encodes the policy as code while leaving the environment implicit in script variables, \method introduces a shared capability level that models the robot embodiment, RGB-measured scene geometry, and grasped objects in one state shared between the Python workspace and the motion layer.
Within each episode, an inner loop couples code reasoning and motion control through three operations on this state.
Before approaching objects, the agent \emph{writes} measured 3D geometry from calibrated RGB views into the state and attaches grasped parts to the hand frame upon pickup.
Before any joint moves, the loop \emph{validates} each candidate motion via zero-step dry runs that license intentional contact on target objects while returning clearance diagnostics and feasible grasp orientations for immediate revision.
During and after execution, the loop \emph{corrects} the state online by measuring finger aperture in wrist images and triggering low-level reflexes that halt motion upon slip or unexpected resistance.
Because this state is rebuilt from live observations in every episode, the capability level retains nothing across episodes, reducing the task level to the benchmark success criterion and at most five optional number-free hints (\cref{sec:method}).
Across held-out layouts on RoboDojo~\citep{chen2026robodojo} and unseen single-arm tasks on RoboVoLo~\citep{chen2026voloagent}, \method outperforms the leading prior-free baselines and transfers across robot embodiments without practice, per-task programs, or depth input (\cref{sec:exp}).

To summarize, our contributions are as follows:
\begin{enumerate}
  \item We audit released manipulation agents on RoboDojo and trace task-level overfitting to an 84\% physical execution bottleneck caused by unmodeled workspace geometry and echoed or delayed feedback.
  \item We propose \method, a two-level agentic robot that grounds code reasoning and motion control in a shared RGB-measured metric state through online writing, dry-run validation, and reflexive correction.
  \item Without practice, per-task programs, or depth input, \method achieves 71.74\% success without hints and 74.44\% with hints on RoboDojo, surpassing the 68.87\% official leader, and reaches 89.7\% zero-shot across 126 unseen RoboVoLo tasks.
\end{enumerate}

\section{Related Work} \label{sec:related}

\paragraph{Learned policies}
Imitation policies~\citep{chi2025visuomotor,zhao2023learning}, vision-language-action models~\citep{brohan2023rt2,kim2024openvla,black2024pi0,intelligence2025pi05}, and world action models~\citep{guo2026vpp2,team2026awomo05} map observations to control commands by encoding manipulation knowledge in network weights trained on demonstrations.
Recent benchmarks including RoboTwin 2.0, RoboMME, and RoboDojo track their scaling across diverse tasks~\citep{chen2025robotwin,dai2026robomme,chen2026robodojo}.
While agentic robots outperform learned policies on most long-horizon tasks in RoboDojo without robot demonstrations, that lead disappears on contact-rich part mating where unmodeled execution limits stateless code agents as well (\cref{sec:diag_where}).

\paragraph{Agentic robots and physical state}
Foundation models entered manipulation as planners over fixed skills~\citep{ahn2022saycan,huang2022inner,lin2023text2motion} and evolved into code-writing agents that invoke perception and control interfaces in a closed loop~\citep{liang2023codeAsPolicy,qu2026roboharness,chu2026openrua,zhang2026harnessvla,chen2026voloagent}.
Classical task and motion planning~\citep{garrett2020pddlstream} and standalone motion planners~\citep{sundaralingam2023curobo} check collision-free paths toward fixed goals but assume pre-specified scene geometry rather than measuring unknown objects, licensing selective contact, and tracking in-hand state transitions.
Existing agentic harnesses leave this physical loop incomplete, modeling only the robot arm~\citep{lou2026knowbody}, building depth clouds without pre-motion validation~\citep{chen2026amp}, passing object notes that never block motion~\citep{gao2026hexashell}, or checking outcomes only after execution~\citep{liu2023reflect}.
\method instead shares one RGB-measured metric state between the Python workspace and the motion layer, enabling counterfactual dry-run validation before moving and reflexive state synchronization during contact.

\paragraph{Cross-episode priors and self-improvement}
To improve reliability over repeated trials, self-improving agents distill past trajectories into revised prompts, rules, or code~\citep{shinn2023reflexion,wang2023voyager}.
Manipulation systems adapt this paradigm by storing skill pages~\citep{gao2026hexashell}, practice memories~\citep{chen2026amp}, synthesized task programs~\citep{si2026pyrualean}, and skill libraries~\citep{lu2026aspire,li2026embodiedevo}.
Our audit shows that on manipulation benchmarks these cross-episode stores primarily memorize scene-tuned execution parameters to compensate for blind open-loop execution, failing to transfer when tasks or objects change.
\method removes the need for cross-episode task memory by resolving geometric feasibility and contact errors online within each episode.
\section{Why Do Agentic Robots Memorize Tasks?} \label{sec:diagnose}

To understand why leading agents trade generality for per-task priors, we audit released systems on RoboDojo~\citep{chen2026robodojo}, a benchmark of 42 bimanual tasks and 12 randomized twins with unseen object instances and clutter.
Our audit combines official leaderboard scores, recorded failure rollouts, released codebases and per-task files, and author-reported ablations, with coding protocols detailed in the supplement.
We trace what these per-task additions store, where execution breaks down without them, and why frozen vision-language models fail to recover online.

\begin{figure*}[t]
  \centering
  \includegraphics[width=\textwidth]{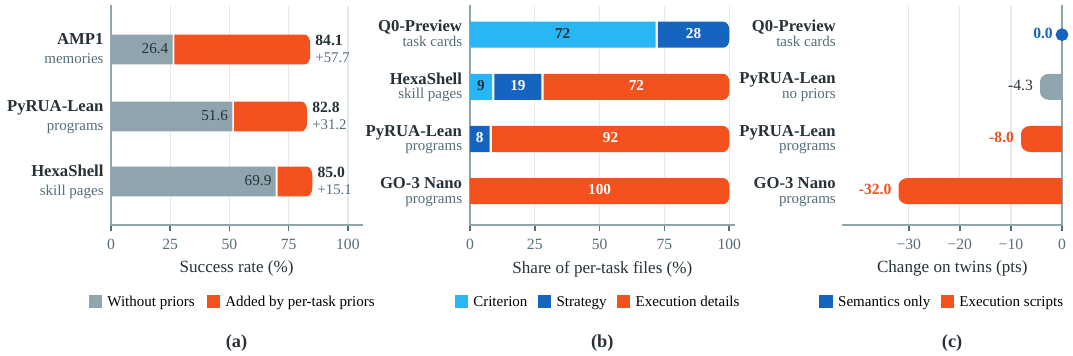}
  \caption{\textbf{Reliance, composition, and fragility of per-task priors on RoboDojo.} \textbf{(a)} Author-reported success rates without and with per-task priors, where skill pages also cut HexaShell reasoning tokens by 44\%. \textbf{(b)} Composition of released per-task files across success criteria, verbal strategy, and hardcoded execution details, counted in words for text and lines for programs. \textbf{(c)} Success rate change on the 12 randomized twin tasks, showing severe drops for execution scripts against zero loss for parameter-free task cards.}
  \label{fig:priors}
  \vspace{-1em}
\end{figure*}

\subsection{What Do Per-Task Priors Encode, and Do They Transfer?} \label{sec:diag_what}

\textbf{Phenomenon.}
Top scores on RoboDojo depend heavily on per-task additions (\cref{fig:priors}a), which lift AMP1 from 26.4\% to 84.1\%~\citep{chen2026amp}, PyRUA-Lean from 51.6\% to 82.8\%~\citep{si2026pyrualean}, and HexaShell from 69.9\% to 85.0\%~\citep{gao2026hexashell}.
Yet these gains are locked to the scenes on which they were tuned.
Every audited release selects its per-task files by internal task identifier rather than from the instruction, leaving unseen tasks unsupported and causing GO-3 Nano~\citep{liu2026go3nano} to score 0\% on the seven tasks lacking a program.
Even within covered tasks, replacing objects with unseen instances in the 12 randomized twins cuts GO-3 Nano by 32.0 percentage points and PyRUA-Lean by 8.0 points (\cref{fig:priors}c).

\textbf{Cause.}
Inspecting the released files separates high-level task semantics, comprising explicit success criteria and concise verbal strategy, from low-level execution details such as grasp heights, gripper widths, step counts, and control scripts (\cref{fig:priors}b).
Execution details make up 72\% of HexaShell skill pages, 92\% of PyRUA-Lean programs, and 100\% of GO-3 Nano scripts.
With skill pages enabled, HexaShell solves more episodes while spending 44\% fewer reasoning tokens, confirming that stored particulars replace online reasoning with scene-specific lookup that breaks once object geometry changes.
By contrast, the task cards of leaderboard leader Q0-Preview~\footnote{\url{https://github.com/XPolicyLab/XPolicyLab/tree/main/policy/Q0_Preview}} contain only success criteria (72\%) and verbal strategy (28\%) with zero execution details, and suffer 0.0 points of loss on the randomized twins compared with a 4.3-point drop for prior-free PyRUA-Lean~\citep{si2026pyrualean}.

\finding{1}{Per-task priors boost benchmark scores by recalling scene-tuned execution details in place of online reasoning, losing up to 32.0 points when objects change whereas parameter-free task semantics transfer without loss.}


\begin{figure*}[t]
  \centering
  \includegraphics[width=\textwidth]{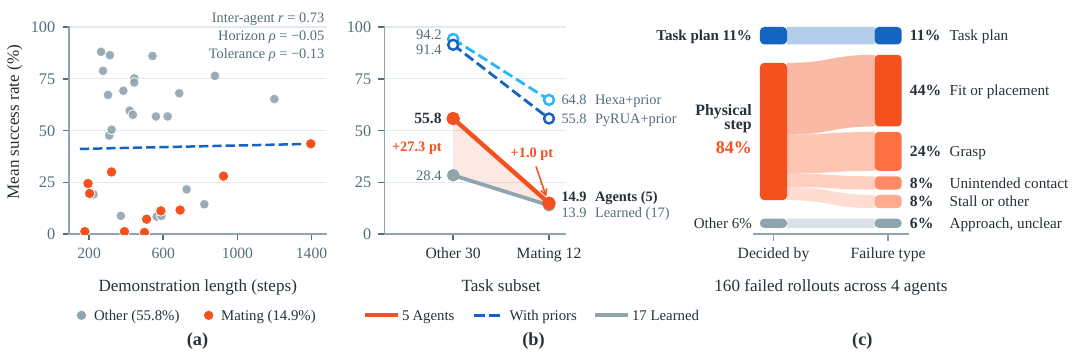}
  \caption{\textbf{Localization of prior-free execution failures on RoboDojo.} \textbf{(a)} Mean agent success across all 42 tasks plotted against horizon length, showing negligible horizon dependence while all 12 part-mating tasks sink into the bottom half. \textbf{(b)} Mean success on 30 non-mating versus 12 part-mating tasks, where the 27.3-point lead of five released agents over 17 learned policies collapses to 1.0 point and steep cliffs persist even with per-task priors. \textbf{(c)} Blind rubric grading of 160 failed rollouts across four agents, attributing 84\% of failures to physical execution against 11\% for task planning.}
  \label{fig:where}
\end{figure*}

\subsection{Where in Execution Do Agents Fail Without Priors?} \label{sec:diag_where}

\textbf{Phenomenon.}
Across the 42 RoboDojo tasks, five released agents fail on largely the same tasks with a mean pairwise Pearson correlation of $r = 0.73$, yet task success shows near-zero Spearman rank correlation with demonstration length or checker tolerance (\cref{fig:where}a).
Failure instead tracks geometric contact precision, capping mean agent success at 55.8\% across 30 non-mating tasks and plunging it to 14.9\% across the 12 part-mating tasks, none of which enters the top 22.
This 40.9-point cliff shrinks the lead over 17 learned policies from 27.3 percentage points to 1.0 point, while per-task priors still leave mating gaps of 29.4 points in HexaShell and 35.6 points in PyRUA-Lean (\cref{fig:where}b).

\textbf{Cause.}
Grading 160 failed rollouts across four agents explains why horizon length is inconsequential whereas contact precision is decisive (\cref{fig:where}c).
High-level planning errors including wrong object selection, goal misreading, or invalid step order decide only 11\% of failures, whereas 84\% occur during physical execution across fit and placement (44\%), grasping (24\%), collisions (8\%), and motion stalls (8\%).
Because stateless policy code issues target poses without modeling the 3D geometry of scene and grasped objects, the model must guess millimeter clearances from 2D images, turning grasps and insertions into open-loop trial and error.

\finding{2}{Without priors, agentic robots are bottlenecked by millimeter-scale physical execution (84\% of failures) rather than long-horizon planning (11\%), culminating in a 40.9-point drop on part mating that erases their advantage over learned policies.}


\begin{figure}[ht]
  \centering
  \includegraphics[width=\linewidth]{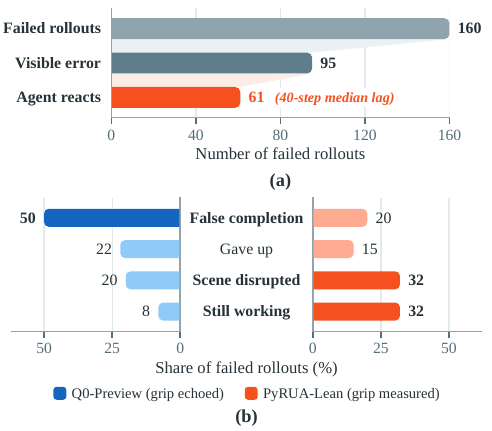}
  \caption{\textbf{Why outer-loop visual feedback fails to salvage errors.} \textbf{(a)} Among 160 failed rollouts, errors are visually clear in 95 episodes yet trigger reactions in only 61 after a 40-step median lag. \textbf{(b)} Terminal outcomes across 40 failures per agent show echoed grip masking missed grasps into 50\% false completions, whereas measured grip without pre-motion checks ends in scene disruption (32\%) or step-limit retries (32\%).}
  \label{fig:why}
\end{figure}

\subsection{Why Can the Model Not Resolve These Failures Online?} \label{sec:diag_why}

\textbf{Phenomenon.}
Placing a frozen model in a visual loop rarely salvages physical errors once they begin.
Across the 160 failed rollouts, half of all first visible errors arise within the initial 37\% of the step budget, leaving ample room to recover, yet only 30\% of rollouts are still working at the step limit.
Although unintended contacts or missed grasps are visually clear in 95 rollouts, agents react in only 61 cases and do so after a median lag of 40 control steps (\cref{fig:why}a).
Terminal outcomes split sharply by gripper sensing (\cref{fig:why}b), with Q0-Preview returning to rest under false completion in 50\% of failures whereas PyRUA-Lean ends with a disrupted scene (32\%) or unconverged retries at the step limit (32\%).

\textbf{Cause.}
Inspecting the released codebases traces this recovery failure to missing validation before motion and aliased or delayed feedback afterward.
Before execution, no audited harness checks candidate trajectories against scene and grasped geometry, as Q0-Preview and PyRUA-Lean omit workspace objects from their motion layers, AMP1 builds depth clouds without collision rejection, and HexaShell passes object estimates only as non-blocking text notes.
After execution, Q0-Preview echoes commanded gripper states rather than measuring finger aperture, masking missed grasps as completed steps.
Measuring gripper width in PyRUA-Lean exposes missed grasps, yet relying on post-motion camera turns without pre-motion checks delays intervention until blind retries knock objects out of reach or exhaust the step budget.

\finding{3}{Outer-loop visual turns cannot substitute for an inner physical loop, because unchecked motions paired with echoed or delayed contact feedback either mask missed grasps as false completions or disrupt the scene before the model reacts.}


\begin{figure*}[ht]
  \centering
  \includegraphics[width=\textwidth]{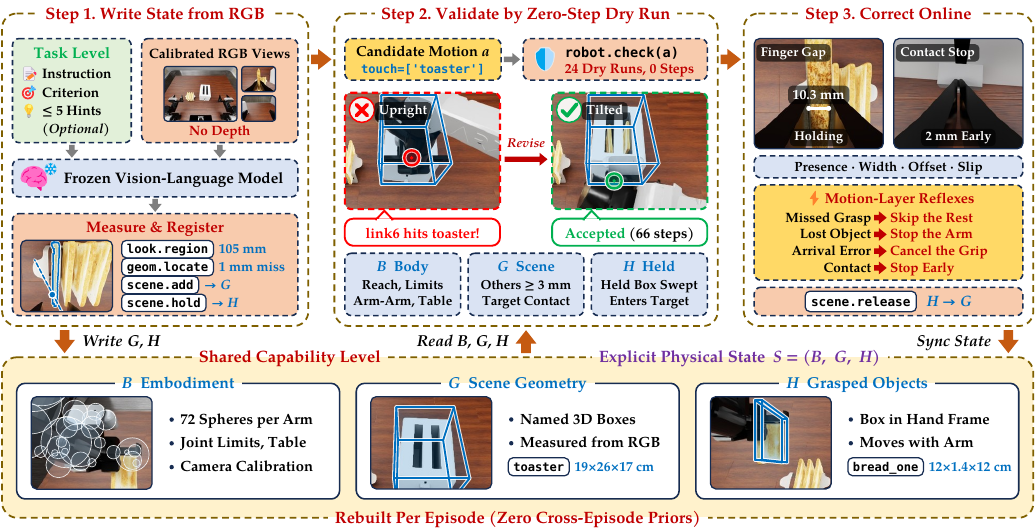}
  \caption{\textbf{Architecture and three-stage inner loop of \method.}}
  \label{fig:method}
\end{figure*}

\subsection{Root-Cause Attribution and Design Principles} \label{sec:diag_synthesis}

Findings 1 through 3 form one causal chain answering why agentic robots memorize tasks.
Because existing harnesses leave workspace and grasped geometry unmodeled in control (\cref{sec:diag_where}) and lack pre-motion validation and real-time contact synchronization (\cref{sec:diag_why}), a frozen model cannot resolve millimeter-scale interactions online.
Designers and self-improvement loops therefore compensate offline by storing scene-tuned execution parameters per task, sacrificing generality (\cref{sec:diag_what}).
Eliminating this reliance without losing precision establishes three design principles for \method.
First, task specification must retain only parameter-free task semantics while carrying zero state across episodes.
Second, a shared capability level must represent the robot embodiment, RGB-measured scene geometry, and grasped objects within one metric state in code.
Third, an inner loop must validate candidate interactions against this state before motion begins and synchronize the state immediately during and after contact (\cref{sec:method}).
\section{Methodology} \label{sec:method}

\method realizes the three design principles of \cref{sec:diag_synthesis} in a two-level agentic architecture (\cref{fig:method}).
A self-contained capability level shared across all tasks grounds physical execution, while an optional task level provides parameter-free task semantics.
In each episode, the capability level builds an explicit metric state $S = (B, G, H)$ in code from calibrated RGB views and joint proprioception, carrying zero state across episodes (\cref{sec:method_state}).
Rather than waiting for post-motion camera turns, an inner loop within each model turn writes measured geometry into $S$, validates candidate motions via zero-step dry runs, and corrects $S$ online during contact (\cref{sec:method_loop}).
Because this inner loop resolves physical feasibility online, \method can operate from a raw instruction alone, while the optional task level adds at most a plain-text success criterion and five number-free hints (\cref{sec:method_task}).

\subsection{Explicit Physical State} \label{sec:method_state}

\textbf{Problem formulation.}
A frozen vision-language model controls a single-arm or bimanual robot across discrete reasoning turns.
At each turn, the model receives a natural-language instruction, optional task-level text, calibrated head and wrist RGB images, and joint proprioception, without depth maps or privileged state.
From these inputs, the model writes executable Python in an episode-scoped workspace to invoke perception primitives and issue motion commands $a$ specifying target end-effector poses and gripper actions.

\textbf{Shared metric state.}
Unlike stateless code policies~\citep{liang2023codeAsPolicy} that guess 2D pixel offsets or hard-code task coordinates, \method shares one mutable metric state,
\begin{equation}
  S = (B, G, H), \label{eq:state}
\end{equation}
between code reasoning and motion control to ground pose synthesis, feasibility verification, and contact ownership.
The embodiment $B$ collects hardware-fixed quantities in the robot frame, including link collision spheres, joint limits, support planes, and camera calibration, so adapting to a new robot replaces only $B$.
The scene geometry $G$ models workspace objects in the world frame as named oriented 3D bounding boxes or upright cylinders with RGB-measured center, extent, and yaw, providing metric targets for grasp and alignment synthesis.
The in-hand state $H$ tracks held-object extent and grasp offset in each gripper frame, allowing generated code to align held parts rather than bare wrists during placement and mating while sweeping held geometry during motion checks.
Whereas $B$ stays fixed per robot, $G$ and $H$ initialize empty ($G = \phi, H = \phi$) every episode, evolve online through RGB measurements and grasp-release ownership transfers, and clear at termination.

\subsection{Three-Stage Inner Loop} \label{sec:method_loop}

Within each reasoning turn, the Python workspace and motion layer interact over $S$ across three stages.

\textbf{Write.}
Before approaching an object, region projection maps segmented RGB masks onto calibrated viewing rays and support planes in $B$ to estimate 3D center, yaw, and extent.
Two-view triangulation then intersects matched feature rays across cameras and uses the 3D ray-miss residual to filter correspondence errors before registration.
Visual reprojection renders candidate finger poses back onto live camera views so residual offsets appear before any joint moves.
Verified objects register into $G$ so Python code can compute grasp and mating poses from measured centers, axes, and extents, while closing a gripper transfers the target into $H$ with its in-hand offset.

\textbf{Validate.}
Before actuation, \texttt{robot.check(a)} evaluates every candidate command $a$ against $S = (B, G, H)$ as a zero-step counterfactual dry run.
On $B$, the check verifies inverse-kinematics reachability, joint limits, dual-arm and support-plane bounds, and the remaining step budget.
On $G$ and $H$, the planned motion must keep all arm spheres in $B$ and any held box in $H$ at least $3\text{~mm}$ clear of non-target objects in $G$.
When $a$ declares an object in $G$ as its contact target, gripper fingers and the held box in $H$ may touch or enter that target for grasping and mating, whereas proximal arm links must still maintain the $3\text{~mm}$ clearance.
A hand starting within $3\text{~mm}$ right after release may also retract provided its clearance does not decrease.
Rejected commands execute zero control steps and return the failure cause, colliding link and object, and up to three reachable grasp orientations so the model revises poses, arm choice, or sub-goal order in place.

\textbf{Correct.}
Because physical execution can still diverge from $S$ via tracking error, off-center grasps, or slips, \method pairs wrist-silhouette sensing with low-level reflexes during motion.
Rather than echoing commanded gripper states (\cref{sec:diag_why}), the loop compares wrist images against calibrated finger silhouettes to measure true aperture, resolving object presence, grasp width, centering offset, and slip.
At motion boundaries, an arrival gate cancels gripper closure if pose error exceeds $5\text{~mm}$ or $5^\circ$, while a grasp reflex flushes queued motions when fingers close on empty space.
During transport and mating, a slip reflex halts the arm after two consecutive empty checks, and guarded contact moves advance slowly until joint tracking error indicates surface resistance.
Confirmed releases return held objects from $H$ to $G$ at the release pose, whereas slips or early stops invalidate stale entries and trigger RGB re-measurement.

\subsection{Optional Parameter-Free Task Level} \label{sec:method_task}

With geometry and contact resolved inside $S$, \method executes unseen tasks from a raw instruction alone when the task level is disabled.
When enabled, task-level text is retrieved strictly by matching the natural-language instruction rather than internal task or asset identifiers.
A plain-text success criterion restates goal predicates, partial-credit rules, failure conditions, and step limits, defining completion without prescribing how to achieve it.
An independently optional hint layer supplies at most five qualitative hints on sub-goal order, grasp mode, or failure conditions to monitor.
To block scene-tuned parameters (\cref{sec:diag_what}), automated static checks ban all numerical values, coordinates, dimensions, angles, and identifiers from every hint.
Every metric quantity must therefore originate from live updates to $S$, keeping task-level guidance invariant to instance geometry and workspace layout (\cref{sec:exp}).
\begin{table*}[ht]
\centering
\small
\setlength{\tabcolsep}{5.2pt}
\setlength{\aboverulesep}{0pt}
\setlength{\belowrulesep}{0pt}
\renewcommand{\arraystretch}{1.15}
\begin{tabular}{llccccccc}
\toprule
\textbf{System} & \textbf{Track / Prior} & \textbf{Gen.} & \textbf{Prec.} & \textbf{Long.} & \textbf{Mem.} & \textbf{Open} & \textbf{Avg. SR} & \textbf{Avg. Score} \\
\midrule
\rowcolor{gray!12} \multicolumn{9}{l}{\textbf{\emph{Learned VLA and WAM policies (official leaderboard)}}} \\
DM0.5~\citep{dexmal2026dm05} & VLA & 10.95 & 16.75 & 19.50 & 47.44 & 2.08  & 19.34 & 24.90 \\
HWM-0 Preview~\cite{horizonrobotics2026hwm0preview} & WAM          & 21.11 & 29.92 & 32.08 & 46.67 & 6.08  & 27.17 & 32.81 \\
VPP2~\citep{guo2026vpp2}                  & WAM          & 29.50 & 35.17 & 37.00 & 55.56 & 4.08  & 32.26 & 39.26 \\
Era0-Preview$^*$ & VLA & 36.06 & 31.83 & 38.42 & 53.89 & 7.42  & 33.52 & 38.63 \\
WALL-OSS-1.0-lite~\citep{walloss2026} & VLA & 37.94 & 29.08 & 32.25 & 56.00 & 19.58 & 34.97 & 42.59 \\
\midrule
\rowcolor{gray!12} \multicolumn{9}{l}{\textbf{\emph{Agentic systems (official leaderboard, $^\dagger$our evaluation)}}} \\
GPT-6-Astra (RoboProbe)~\citep{zhang2026roboprobe} & Zero-prior & 30.50 & 4.00  & 8.25  & 38.67 & 31.00 & 22.48 & 28.97 \\
PhysicalRSI~\citep{zhou2026improves} & Programs + VLA & 15.62 & 32.50 & 37.33 & 46.56 & 24.92 & 31.38 & 36.27 \\
EmbodiedEvo~\citep{li2026embodiedevo}          & Skill library  & 30.83 & 16.25 & 21.75 & 76.67 & 49.25 & 38.95 & 45.08 \\
WorldScape-R$^2$SI~\citep{su2026worldscape} & Agent + WAM & 35.83 & 15.50 & 34.25 & 63.67 & 47.50 & 39.35 & 46.58 \\
HexaShell-Preview~\citep{gao2026hexashell} & Task tools & 34.50 & 32.00 & 31.50 & 81.00 & 55.25 & 46.85 & 53.18 \\
PyRUA-Lean~\citep{si2026pyrualean} & Zero-prior & 43.17 & 38.25 & 43.75 & 68.33 & 58.25 & 50.35 & 55.26 \\
GO-3 Nano Preview~\citep{liu2026go3nano}       & Programs + WAM & 33.67 & \textbf{76.00} & 53.50 & 63.67 & 55.25 & 56.42 & 61.90 \\
Q0-Preview$^*$ & Task cards & \underline{58.67} & 58.50 & 58.50 & 93.67 & \underline{75.00} & 68.87 & 74.20 \\
\rowcolor{myred!10} \textbf{\method (w/o hints)}$^\dagger$ & Criterion & 58.10 & 62.85 & \underline{64.24} & \underline{98.15} & \textbf{75.35} & \underline{71.74} & \underline{77.34} \\
\rowcolor{myred!10} \textbf{\method}$^\dagger$             & Criterion + hints & \textbf{62.50} & \underline{68.40} & \textbf{65.97} & \textbf{100.00} & \textbf{75.35} & \textbf{74.44} & \textbf{79.56} \\
\bottomrule
\end{tabular}
\caption{\textbf{Performance comparison on the RoboDojo-Sim benchmark across five capability dimensions.} Columns detail the per-dimension success rates (\%), alongside the overall average success rate (Avg.\ SR) and average progress score (Avg.\ Score). The \textbf{best} and \underline{second-best} results are highlighted accordingly. $^*$ Citation pending; code is available. $^\dagger$ Evaluated over 2,100 episodes (seeds 0/1/2) by the authors; to be updated upon official release.}
\label{tab:main_robodojo}
\vspace{-1em}
\end{table*}

\begin{figure*}[ht]
  \centering
  \includegraphics[width=\textwidth]{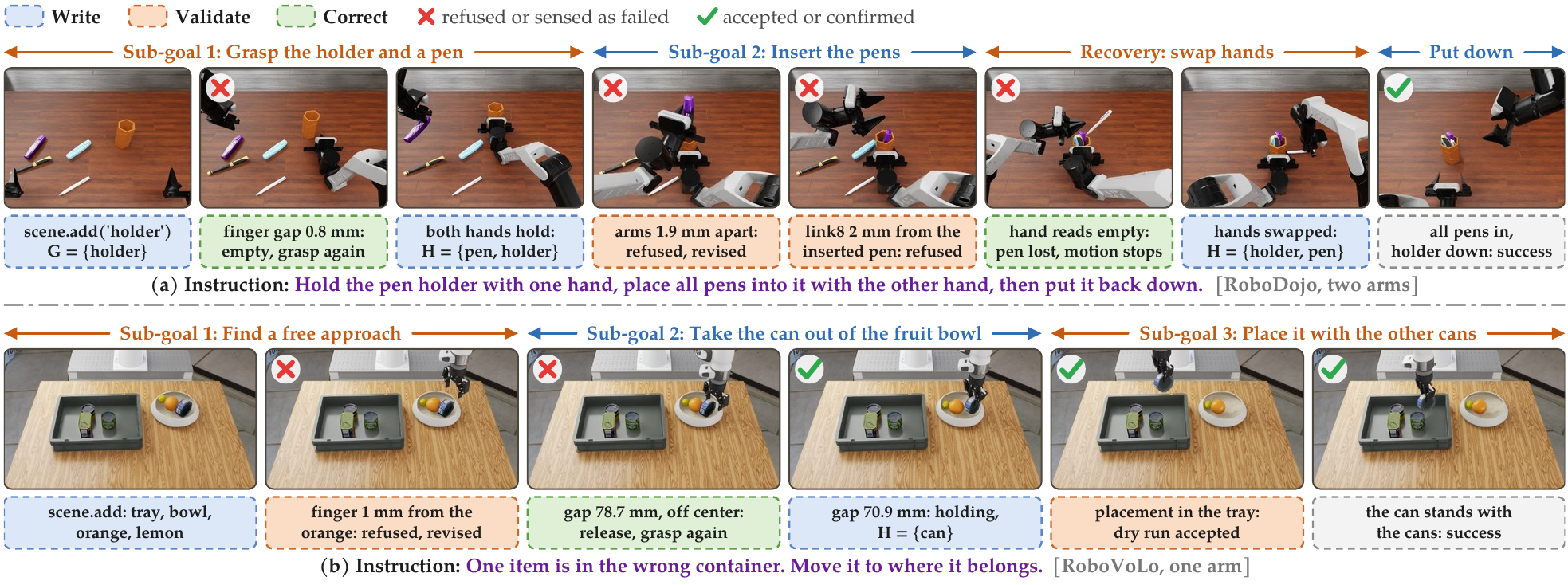}
  \caption{\textbf{Online recovery through inner-loop state synchronization.} \textbf{(a)} When a grasped pen slips mid-transit, two consecutive empty wrist-aperture checks trigger the transport reflex to halt motion immediately, prompting the model to re-measure the fallen pen in $G$ and transfer the pickup to the opposite hand. \textbf{(b)} Wrist-silhouette sensing detects an off-center grasp on a beverage can at $78.7\text{~mm}$ aperture prior to lifting, triggering an immediate release and centered re-grasp at $70.9\text{~mm}$ for accurate placement.}
  \label{fig:qualitative}
  \vspace{-1em}
\end{figure*}

\section{Experiments} \label{sec:exp}

\textbf{Benchmarks and metrics.}
RoboDojo-Sim~\cite{chen2026robodojo} comprises 42 bimanual tasks (54 configurations) across five dimensions, namely Generalization (12 tasks, each with a randomized twin), Precision (8), Long-Horizon (8), Memory (6), and Open (8).
We report per-dimension success rates (\%), their five-dimension mean (Avg.\ SR), and the progress score (Avg.\ Score).
RoboVoLo~\cite{chen2026voloagent} evaluates zero-shot transfer across 126 unseen single-arm tasks on a Franka Panda by task success rate (\%).

\textbf{Baselines.}
Table~\ref{tab:main_robodojo} compares against official RoboDojo leaderboard entries~\cite{chen2026robodojo} across learned VLA and WAM policies and agentic systems, spanning direct backbone probing (GPT-6-Astra), agent-policy hybrids (GO-3 Nano Preview~\cite{liu2026go3nano}), and prior-free harnesses led by PyRUA-Lean~\cite{si2026pyrualean} and Q0-Preview.
On RoboVoLo, we compare against the native VoLoAgent~\cite{chen2026voloagent} harness.

\textbf{Implementation details.}
\method queries a frozen GPT-6-Astra model.
On RoboDojo, it shares the kinematic interface and embodiment model $B$ of Q0-Preview so gains isolate $(G, H)$ and the inner loop, whereas RoboVoLo replaces only $B$.
Every turn provides calibrated head and wrist RGB views and joint proprioception, with no depth, privileged state, or prior practice.
The optional task level supplies the success criterion on all 42 RoboDojo tasks and at most five number-free hints on the 34 non-Open tasks, and is disabled on RoboVoLo.
Evaluations run locally in the official containers under identical checkers, step limits, and scoring across 2,100 RoboDojo episodes and 126 RoboVoLo episodes, with full details in the supplementary material.

\subsection{Main Results on RoboDojo} \label{sec:exp_main}

\textbf{Capability-level grounding.}
Across 2,100 RoboDojo episodes (\cref{tab:main_robodojo}), \method without hints reaches 71.74\% Avg.\ SR from the instruction and success criterion alone.
Comparing this hint-free variant against direct RoboProbe prompting on the identical frozen GPT-6-Astra backbone (22.48\%) shows that execution fails primarily from ungrounded control rather than VLM reasoning.
Even against Q0-Preview (68.87\%), which shares the same kinematic interface while adding per-task strategy cards, hint-free \method leads across Precision, Long-Horizon, and Memory by tracking $(G, H)$ and correcting contact drift online (\cref{fig:qualitative}a).

\textbf{Precision without sacrificing generality.}
Whereas program-assisted agents such as GO-3 Nano Preview peak on Precision (76.00\%) at the cost of collapsing on Generalization (33.67\%) under randomized twins, measuring geometry live per episode keeps \method strong across both regimes.
Adding at most five number-free hints on the 34 non-Open tasks lifts overall success to 74.44\% and reaches 100.00\% on Memory, ranking first on four of the five dimensions.
Because these hints specify qualitative task structure free of numerical coordinates or dimensions, they resolve multi-stage ambiguity while preserving instance generality.

\begin{table}[ht]
\centering
\small
\setlength{\tabcolsep}{5.5pt}
\setlength{\aboverulesep}{0pt}
\setlength{\belowrulesep}{0pt}
\renewcommand{\arraystretch}{1.15}
\begin{tabular}{lccccc}
\toprule
\textbf{Method} & \textbf{Sense} & \textbf{Mem.} & \textbf{Ref.} & \textbf{Know.} & \textbf{All} \\
\midrule
\rowcolor{gray!12} \multicolumn{6}{l}{\textbf{\emph{Single action models}}} \\
$\pi_{0.5}$~\citep{intelligence2025pi05} & 11.1 & 13.1 & 16.7 & 9.4  & 12.6 \\
MolmoBot~\citep{deshpande2026molmobot} & 6.7 & 22.6 & 5.2  & 4.2  & 9.3  \\
DreamZero~\citep{ye2026dreamzero} & 13.3 & 15.9 & 4.2 & 3.1 & 8.8 \\
\rowcolor{gray!12} \multicolumn{6}{l}{\textbf{\emph{Code as policy or TAMP with a VLM}}} \\
CaP-X~\citep{fu2026capx} & 15.6 & 15.5 & 7.3  & 2.1  & 9.8  \\
TiPToP~\citep{shen2026tiptop} & 3.3 & 1.2 & 20.8 & 22.9 & 12.6 \\
\rowcolor{gray!12} \multicolumn{6}{l}{\textbf{\emph{VoLoAgent (VLM orchestrator)}}} \\
No VLA & 32.2 & 13.1 & 9.4  & 16.7 & 17.8 \\
Only VLA & 44.4 & 34.5 & 40.6 & 20.8 & 35.0 \\
Full & \underline{54.4} & \underline{36.9} & \underline{51.0} & \underline{25.0} & \underline{41.8} \\
\rowcolor{myred!10} \textbf{\method} & \textbf{96.9} & \textbf{83.3} & \textbf{96.9} & \textbf{81.3} & \textbf{89.7} \\
\bottomrule
\end{tabular}
\caption{\textbf{Zero-shot cross-embodiment transfer on RoboVoLo.} Success rate (\%) on the Common Sense (Sense), Memory (Mem.), Complex References (Ref.), and World Knowledge (Know.) suites and over all tasks. The \textbf{best} and \underline{second-best} are highlighted.}
\label{tab:robovolo}
\vspace{-1em}
\end{table}

\subsection{Zero-Shot Cross-Embodiment Transfer} \label{sec:exp_transfer}

On RoboVoLo (\cref{tab:robovolo}), \method transfers zero-shot to a single-arm Franka Panda across 126 unseen tasks by replacing only $B$ and disabling the entire task level.
In this open-instruction regime, end-to-end action models remain below 13\%, while open-loop VLM code and TAMP baselines (CaP-X, TiPToP) stall at 9.8\% to 12.6\% despite strong high-level planners.
Delegating actuation to a learned policy in VoLoAgent raises overall success to 41.8\%, yet black-box execution drift still bottlenecks multi-step Memory (36.9\%) and World Knowledge (25.0\%).
Replacing open-loop scripts and black-box action heads with shared $(G, H)$ grounding lifts \method to 89.7\% overall and above 81\% across all four suites.
Once online validation and wrist-reflex recovery (\cref{fig:qualitative}b) absorb low-level contact uncertainty, the frozen VLM's native common sense, memory, referential grounding, and world knowledge translate directly into physical task completion.

\newcommand{\tbd}[1]{#1}

\subsection{Ablations and Physical Boundaries} \label{sec:exp_ablation}

\begin{table}[!ht]
  \centering
  \footnotesize
  \setlength{\tabcolsep}{4.2pt}
  \begin{tabular}{lcccc}
    \toprule
    \textbf{Variant} & \textbf{Non-Mate} & \textbf{Mate} & \textbf{Avg.\ SR} & \textbf{Score} \\
    \midrule
    Q0-Preview (task cards)         & 80.0 & 33.5 & 68.87 & 74.20 \\
    \midrule
    w/o in-hand state $H$           & \tbd{80.6} & \tbd{34.7} & \tbd{69.18} & \tbd{74.89} \\
    w/o dry-run \texttt{check}      & \tbd{77.9} & \tbd{35.4} & \tbd{67.31} & \tbd{72.64} \\
    w/o wrist \& reflexes           & \tbd{74.8} & \tbd{31.2} & \tbd{63.68} & \tbd{68.45} \\
    \textbf{\method (w/o hints)}  & \underline{82.3} & \textbf{40.8} & \underline{71.74} & \underline{77.34} \\
    \rowcolor{red!8}
    \textbf{\method}              & \textbf{86.7} & \underline{37.5} & \textbf{74.44} & \textbf{79.56} \\
    \bottomrule
  \end{tabular}
  \caption{\textbf{Ablations and contact breakdown on RoboDojo.} Success rates (\%) across non-mating (30) and part-mating (12) tasks alongside five-dimension Avg.\ SR and Avg.\ Score.}
  \label{tab:ablation}
  \vspace{-1em}
\end{table}

\textbf{Component ablations.}
Starting from hint-free \method (71.74\% Avg.\ SR), Tab.~\ref{tab:ablation} ablates each capability-level mechanism without task hints across the 30 non-mating and 12 part-mating tasks.
Dropping in-hand state $H$ barely affects non-mating transport (\tbd{80.6}\%) yet drops part-mating from 40.8\% to \tbd{34.7}\% due to wrist-centered misalignment.
Disabling \texttt{robot.check(a)} removes zero-step dry runs (invoked \tbd{9,566} times to block \tbd{711} collisions), hurting multi-step non-mating motions (\tbd{77.9}\%) as well as mating approaches (\tbd{35.4}\%).
Removing wrist-silhouette sensing and reflexes causes the steepest drop (\tbd{63.68}\% Avg.\ SR), as echoed gripper states reintroduce missed-grasp false completions and unhalted slips.

\textbf{Physical boundaries.}
Comparing contact regimes also clarifies where capability grounding and qualitative hints act.
Hint-free \method lifts part-mating from 33.5\% in Q0-Preview to 40.8\% through two-view triangulation, centered re-grasps, and resistance stops, whereas qualitative hints primarily boost multi-stage non-mating execution (82.3\% to 86.7\%) while keeping mating at 37.5\%.
Remaining failures concentrate in sub-millimeter blind insertions where rigid RGB boxes miss internal chamfers and joint-tracking error is coarser than force-torque sensing.

\section{Conclusion} \label{sec:conclusion}

We traced task-level overfitting in agentic manipulation to an 84\% physical execution bottleneck caused by stateless open-loop control.
\method resolves this bottleneck by coupling code reasoning and motion control over an online RGB-measured state $S = (B, G, H)$ via zero-step dry runs and wrist-reflex correction, alongside an optional parameter-free task level.
\method achieves 74.44\% Avg.\ SR on RoboDojo and transfers zero-shot to 126 RoboVoLo tasks at 89.7\% by replacing only $B$.




{
    \small
    \bibliographystyle{ieeenat_fullname}
    \bibliography{main}

@misc{intelligence2025pi05,
  title={$\pi_{0.5}$: a Vision-Language-Action Model with Open-World Generalization}, 
  author={Physical Intelligence and Kevin Black and Noah Brown and James Darpinian and Karan Dhabalia and Danny Driess and Adnan Esmail and Michael Equi and Chelsea Finn and Niccolo Fusai and Manuel Y. Galliker and Dibya Ghosh and Lachy Groom and Karol Hausman and Brian Ichter and Szymon Jakubczak and Tim Jones and Liyiming Ke and Devin LeBlanc and Sergey Levine and Adrian Li-Bell and Mohith Mothukuri and Suraj Nair and Karl Pertsch and Allen Z. Ren and Lucy Xiaoyang Shi and Laura Smith and Jost Tobias Springenberg and Kyle Stachowicz and James Tanner and Quan Vuong and Homer Walke and Anna Walling and Haohuan Wang and Lili Yu and Ury Zhilinsky},
  year={2025},
  eprint={2504.16054},
  archivePrefix={arXiv},
  primaryClass={cs.LG}
}

@article{team2026awomo05,
  title={Awomo-0.5 Technical Report},
  author={Team, Awomo-WAM},
  year={2026}
}

@article{guo2026vpp2,
  title={Video Prediction Policy 2: Predict Better, Act Better},
  author={Guo, Yanjiang and Yan, Haodong and Zhong, Zhide and Zhang, Zhongru and Yang, Qingyuan and Lu, Qingzhou and Chen, Xiaoyu and Wang, Yen-Jen and Deng, Shuying and Yang, Chenghan and others},
  journal={arXiv preprint arXiv:2610.10270},
  year={2026}
}

@article{lu2026aspire,
  title={ASPIRE: Agentic/Skills Discovery for Robotics},
  author={Lu, Runyu and Wu, Yubo and Kou, Ethan and Fu, Letian and Xiao, Wenli and Mandlekar, Ajay and Xu, Yinzhen and Shi, Guanya and Goldberg, Ken and Chen, Ang and others},
  journal={arXiv preprint arXiv:2607.00272},
  year={2026}
}

@article{chen2026voloagent,
  title={VoLo: A Physical Orchestrator for Open-Vocabulary Long-Horizon Manipulation},
  author={Chen, Siyi and Hadfield, Hugo and Zook, Alex and Uy, Mikaela Angelina and Song, Chan Hee and Coumans, Erwin and Yang, Xuning and Ladhak, Faisal and Qu, Qing and Birchfield, Stan and others},
  journal={arXiv preprint arXiv:2606.07723},
  year={2026}
}

@article{chen2026robodojo,
  title={RoboDojo: A unified sim-and-real benchmark for comprehensive evaluation of generalist robot manipulation policies},
  author={Chen, Tianxing and Chen, Yue and Li, Zixuan and Tang, Junyuan and Su, Kailun and Lu, Haoran and Wan, Weijie and Chen, Baijun and Liu, Songling and Yan, Haowen and others},
  journal={arXiv preprint arXiv:2607.04434},
  year={2026}
}

@article{dai2026robomme,
  title={Robomme: Benchmarking and understanding memory for robotic generalist policies},
  author={Dai, Yinpei and Fu, Hongze and Lee, Jayjun and Liu, Yuejiang and Zhang, Haoran and Yang, Jianing and Finn, Chelsea and Fazeli, Nima and Chai, Joyce},
  journal={arXiv preprint arXiv:2603.04639},
  year={2026}
}

@article{chen2025robotwin,
  title={Robotwin 2.0: A scalable data generator and benchmark with strong domain randomization for robust bimanual robotic manipulation},
  author={Chen, Tianxing and Chen, Zanxin and Chen, Baijun and Cai, Zijian and Liu, Yibin and Li, Zixuan and Liang, Qiwei and Lin, Xianliang and Ge, Yiheng and Gu, Zhenyu and others},
  journal={arXiv preprint arXiv:2506.18088},
  year={2025}
}

@inproceedings{liang2023codeAsPolicy,
  title={Code as policies: Language model programs for embodied control},
  author={Liang, Jacky and Huang, Wenlong and Xia, Fei and Xu, Peng and Hausman, Karol and Ichter, Brian and Florence, Pete and Zeng, Andy},
  booktitle={2023 IEEE International conference on robotics and automation (ICRA)},
  pages={9493--9500},
  year={2023},
  organization={IEEE}
}

@article{zhang2026harnessvla,
  title={Harness vla: Steering frozen vlas into reliable manipulation primitives via memory-guided agents},
  author={Zhang, Yixian and Zhang, Huanming and Gao, Feng and Li, Xiao and Liu, Zhihao and Nie, Yi and Zhu, Chunyang and Qiu, Jiaxing and Yan, Yuchen and Liu, Jiyuan and others},
  journal={arXiv preprint arXiv:2607.08448},
  year={2026}
}

@article{qu2026roboharness,
  title={RoboHarness: A Simple Harness Outperforms VLA and World Actions Models},
  author={Qu, Bince and Chen, Wei and Zhang, Bo},
  journal={arXiv preprint arXiv:2610.14018},
  year={2026}
}

@article{gao2026hexashell,
  title={HexaShell: A Thin Harness for Exploring the Limits of VLM Agents as Robot Coding Agents},
  author={Gao, Hongcheng and Zhou, Alex and Zhu, Jay and Zheng, Zelin and Ge, Shijia and Li, Xiping and Wu, Di and Wang, Yazhe and Zeng, Jianshu and Shangguan, Xuan and others},
  journal={arXiv preprint arXiv:2610.23479},
  year={2026}
}

@article{li2026embodiedevo,
  title={EmbodiedEvo: Self-Evolving Coding Agent For Physical Intelligence},
  author={Li, Wenyi and Chi, Yizhe and Zheng, Youjie and Liu, Chunyu and Wang, Xiaoqiu and Gao, Mingju and Jiang, Zheng and Hong, Deyao and Xiao, Calvin and Yang, Kaisen and others},
  journal={arXiv preprint arXiv:2610.18867},
  year={2026}
}

@article{si2026pyrualean,
  title={Fewer tokens, better action: GPT-6 Astra robot agents with 14\% higher success rate but 65\% fewer tokens},
  author={Si, Ruiyang and Bi, Jianxin and Yang, Shunyu and Ni, Rui and Huang, Wenbo and Wang, Qiang and Jiang, Shulong and Wang, Duomin and Li, Xiuyu and Feng, Haiwen and others},
  journal={arXiv preprint arXiv:2610.01939},
  year={2026}
}

@article{chen2026amp,
  title={On Agentic Manipulation Policies},
  author={Chen, Chen and Bagherieh, Omid and Appiah Balaji, Naveen Nikamanth and Gonzalez, Jesse T. and Heravi, Negin and Islam, Fahad and Li, Xueting and Regli, Jean-Baptiste and Ren, Kejia and {\v{S}}vec, Petr and Yoon, David J. and M{\"u}ller, Matthias and Koltun, Vladlen},
  journal={arXiv preprint arXiv:2611.09892},
  year={2026}
}

@misc{chu2026openrua,
  title={OpenRUA: Robot-Use Agents Are Zero-Shot Visuomotor Policies}, 
  author={Zhaoyang Chu and Earl T. Barr and Claire Le Goues and Peter O'Hearn and Mark Harman and Federica Sarro and He Ye},
  year={2026},
}

@misc{liu2026go3nano,
  title={GE-Act 2.0: Pretraining and Scaling a World-Action Model for Robotic Manipulation}, 
  author={Renhang Liu and Wenzhi Zhao and Zhuo Yang and Liliang Chen and Pengfei Zhou and Shengcong Chen and Guanghui Ren and Youlun Peng and Rongjun Jin and Nan Wang and Sukai Wang and Xindong He and Jinyuan Feng and Ziyu Xiong and Linqing Zhong and Yifei Wei and Feng Han and Long Zhang and Da Huang and Nanshu Zhao and Chenghao Yin and Mo Wu and Zhaodong Yan and Kongtao Hu and Yuxiang Yan and Aogelijiang Niyazi and Yu Fang and Jia Zeng and Lizhu Meng and Daizhen Lv and Haoyu Cao and Zhiwen Hou and Lianjin Ye and Yuehan Niu and Zhikai Cai and Xuan Hu and Hui Min and Xiongfeng Cai and Yue Liao and Jing Wu and Soujanya Poria and Ye Li and Sanping Zhou and Maoqing Yao and AgiBot Research Team},
  year={2026},
  eprint={2609.05588},
  archivePrefix={arXiv},
  primaryClass={cs.RO}
}

@article{brohan2023rt2,
  title={Rt-2: Vision-language-action models transfer web knowledge to robotic control},
  author={Brohan, Anthony and Brown, Noah and Carbajal, Justice and Chebotar, Yevgen and Chen, Xi and Choromanski, Krzysztof and Ding, Tianli and Driess, Danny and Dubey, Avinava and Finn, Chelsea and others},
  journal={arXiv preprint arXiv:2307.15818},
  year={2023}
}

@article{black2024pi0,
  title={$\pi_0$: A Vision-Language-Action Flow Model for General Robot Control},
  author={Black, Kevin and Brown, Noah and Driess, Danny and Esmail, Adnan and Equi, Michael and Finn, Chelsea and Fusai, Niccolo and Groom, Lachy and Hausman, Karol and Ichter, Brian and others},
  journal={arXiv preprint arXiv:2410.24164},
  year={2024}
}

@article{kim2024openvla,
  title={Openvla: An open-source vision-language-action model},
  author={Kim, Moo Jin and Pertsch, Karl and Karamcheti, Siddharth and Xiao, Ted and Balakrishna, Ashwin and Nair, Suraj and Rafailov, Rafael and Foster, Ethan and Lam, Grace and Sanketi, Pannag and others},
  journal={arXiv preprint arXiv:2406.09246},
  year={2024}
}

@article{zhao2023learning,
  title={Learning fine-grained bimanual manipulation with low-cost hardware},
  author={Zhao, Tony Z and Kumar, Vikash and Levine, Sergey and Finn, Chelsea},
  journal={arXiv preprint arXiv:2304.13705},
  year={2023}
}

@misc{ahn2022saycan,
  title={Do As I Can, Not As I Say: Grounding Language in Robotic Affordances}, 
  author={Michael Ahn and Anthony Brohan and Noah Brown and Yevgen Chebotar and Omar Cortes and Byron David and Chelsea Finn and Chuyuan Fu and Keerthana Gopalakrishnan and Karol Hausman and Alex Herzog and Daniel Ho and Jasmine Hsu and Julian Ibarz and Brian Ichter and Alex Irpan and Eric Jang and Rosario Jauregui Ruano and Kyle Jeffrey and Sally Jesmonth and Nikhil J Joshi and Ryan Julian and Dmitry Kalashnikov and Yuheng Kuang and Kuang-Huei Lee and Sergey Levine and Yao Lu and Linda Luu and Carolina Parada and Peter Pastor and Jornell Quiambao and Kanishka Rao and Jarek Rettinghouse and Diego Reyes and Pierre Sermanet and Nicolas Sievers and Clayton Tan and Alexander Toshev and Vincent Vanhoucke and Fei Xia and Ted Xiao and Peng Xu and Sichun Xu and Mengyuan Yan and Andy Zeng},
  year={2022},
  eprint={2204.01691},
  archivePrefix={arXiv},
  primaryClass={cs.RO}
}

@article{lin2023text2motion,
  title={Text2motion: From natural language instructions to feasible plans},
  author={Lin, Kevin and Agia, Christopher and Migimatsu, Toki and Pavone, Marco and Bohg, Jeannette},
  journal={Autonomous Robots},
  volume={47},
  number={8},
  pages={1345--1365},
  year={2023},
  publisher={Springer}
}

@article{huang2022inner,
  title={Inner monologue: Embodied reasoning through planning with language models},
  author={Huang, Wenlong and Xia, Fei and Xiao, Ted and Chan, Harris and Liang, Jacky and Florence, Pete and Zeng, Andy and Tompson, Jonathan and Mordatch, Igor and Chebotar, Yevgen and others},
  journal={arXiv preprint arXiv:2207.05608},
  year={2022}
}

@misc{chi2025visuomotor,
  title={Visuomotor policy learning via action diffusion},
  author={Chi, Cheng and Feng, Siyuan and Xu, Zhenjia and Cousineau, Eric A and Burchfiel, Benjamin and Song, Shuran and others},
  year={2025},
  month=sep # "~4",
  publisher={Google Patents},
  note={US Patent App. 18/594,842}
}

@article{lou2026knowbody,
  title={Know your body: A harness for direct and self-improving robot control with VLMs},
  author={Lou, Zeyu and Zeng, Yanhong and Wang, Yong and Si, Chenyang},
  journal={arXiv preprint arXiv:2609.28530},
  year={2026}
}

@article{sundaralingam2023curobo,
  title={curobo: Parallelized collision-free minimum-jerk robot motion generation},
  author={Sundaralingam, Balakumar and Hari, Siva Kumar Sastry and Fishman, Adam and Garrett, Caelan and Van Wyk, Karl and Blukis, Valts and Millane, Alexander and Oleynikova, Helen and Handa, Ankur and Ramos, Fabio and others},
  journal={arXiv preprint arXiv:2310.17274},
  year={2023}
}

@inproceedings{garrett2020pddlstream,
  title={Pddlstream: Integrating symbolic planners and blackbox samplers via optimistic adaptive planning},
  author={Garrett, Caelan Reed and Lozano-P{\'e}rez, Tom{\'a}s and Kaelbling, Leslie Pack},
  booktitle={Proceedings of the international conference on automated planning and scheduling},
  volume={30},
  pages={440--448},
  year={2020}
}

@article{liu2023reflect,
  title={Reflect: Summarizing robot experiences for failure explanation and correction},
  author={Liu, Zeyi and Bahety, Arpit and Song, Shuran},
  journal={arXiv preprint arXiv:2306.15724},
  year={2023}
}

@article{wang2023voyager,
  title={Voyager: An open-ended embodied agent with large language models, 2023},
  author={Wang, Guanzhi and Xie, Yuqi and Jiang, Yunfan and Mandlekar, Ajay and Xiao, Chaowei and Zhu, Yuke and Fan, Linxi and Anandkumar, Anima},
  volume={2},
  number={11},
  year={2023}
}

@article{shinn2023reflexion,
  title={Reflexion: Language agents with verbal reinforcement learning},
  author={Shinn, Noah and Cassano, Federico and Gopinath, Ashwin and Narasimhan, Karthik and Yao, Shunyu},
  journal={Advances in neural information processing systems},
  volume={36},
  pages={8634--8652},
  year={2023}
}

@article{su2026worldscape,
  title={WorldScape Policy 2.0: Empowering Steerable World Action Modeling with Reasoning-Augmented Memory},
  author={Su, Haisheng and Liu, Zongdai and Jin, Xin and Dou, Haoxuan and Hu, Chengming and Li, Baorun and Liu, Zhanwang and Xu, Ruiyan and Fang, Jianjie and Zhang, Xin and others},
  journal={arXiv preprint arXiv:2607.18840},
  year={2026}
}

@article{zhang2026roboprobe,
  title={An unexpected robot policy: Early evaluations of GPT-6 Astra on RoboDojo and beyond},
  author={Zhang, Wenbo and Wang, Kaixuan and Ouyang, Yutao and Huang, Xiaoyu and Li, Liyang and Su, Kailun and Jin, Weiyang and Chai, Wenhao and Liang, Haotian and Dou, Zhiyang and others},
  journal={arXiv preprint arXiv:2609.24170},
  year={2026}
}

@article{deshpande2026molmobot,
  title={{MolmoB0T}: Large-Scale Simulation Enables Zero-Shot Manipulation},
  author={Deshpande, Abhay and Guru, Maya and Hendrix, Rose and Jauhri, Snehal and Eftekhar, Ainaz and Tripathi, Rohun and Argus, Max and Salvador, Jordi and Fang, Haoquan and Wallingford, Matthew and others},
  journal={arXiv preprint arXiv:2603.16861},
  year={2026}
}

@article{ye2026dreamzero,
  title={World Action Models are Zero-shot Policies},
  author={Ye, Seonghyeon and Ge, Yunhao and Zheng, Kaiyuan and Gao, Shenyuan and Yu, Sihyun and Kurian, George and Indupuru, Suneel and Tan, You Liang and Zhu, Chuning and Xiang, Jiannan and others},
  journal={arXiv preprint arXiv:2602.15922},
  year={2026}
}

@article{fu2026capx,
  title={{CaP-X}: A Framework for Benchmarking and Improving Coding Agents for Robot Manipulation},         
  author={Fu, Letian and Yu, Justin and El-Refai, Karim and Kou, Ethanang and Xiao, Wenli and Wang, Guanzhi and Niu, Dantong and Li, Fei-Feiand others},     
  journal={arXiv preprint arXiv:2603.22435},
  year={2026}
}

@article{shen2026tiptop,
  title={{TiPToP}: A Modular Open-Vocabulary Robot Manipulation System That Plans},
  author={Shen, William and Kumar, Nishanth and Chintalapudi, Sahit and Lindeborg, Ryan and Wang, Jie and Watson, Christopher and Hu, Edward and Cao, Jing and Jayaraman, Dinesh and Kaelbling, Leslie Pack and Lozano-P{\'e}rez, Tom{\'a}s},
  journal={arXiv preprint arXiv:2603.09971},
  year={2026}
}

@misc{horizonrobotics2026hwm0preview,
  title={{HWM-0-Preview}: Eval-Only {RoboDojo} Adapter},
  author={{Horizon Robotics}},
  year={2026},
  howpublished={XPolicyLab pull request 189, \url{https://github.com/XPolicyLab/XPolicyLab/pull/189}}
}

@misc{dexmal2026dm05,
  title={{DM0.5}: An Open-World Foundation Model for General-Purpose Embodied Intelligence},
  author={{Dexmal Team}},
  year={2026},
  month={July},
  howpublished={\url{https://www.dexmal.com/blog/dm0.5/index_en.html}}
}

@article{walloss2026,
  title={{Wall-OSS-0.5} Technical Report},
  author={Yu, Ryan and Zhang, Pushi and Liu, Starrick and Liu, Brae and Kang, Miracle and Li, Shalfun and Shi, Lights and Ma, Ellie and Yang, Ping and Pan, Chris and others},
  journal={arXiv preprint arXiv:2605.30877},
  year={2026}
}

@article{zhou2026improves,
  title={Who improves the robot? toward physical recursive self-improvement},
  author={Zhou, Hai and Yang, Fan and Chen, Zeyi and Zhang, Lejun and Fu, Chenyang and Li, Jianping and Zhu, Jiayi and Liu, Xianyang and Yang, Yingxuan and Meng, Lili and others},
  journal={arXiv preprint arXiv:2610.18842},
  year={2026}
}
}


\end{document}